\documentclass[11pt]{article}

\usepackage[preprint]{acl}

\usepackage{times}
\usepackage{latexsym}

\usepackage[T1]{fontenc}

\usepackage[utf8]{inputenc}

\usepackage{microtype}

\usepackage{inconsolata}

\usepackage{graphicx}
\usepackage{booktabs}
\usepackage{amsmath}
\usepackage{multirow}
\usepackage{tabularx}
\usepackage{array}
\usepackage{enumitem}
\usepackage{placeins}
\usepackage{capt-of}
\usepackage{seqsplit}

\newcolumntype{Y}{>{\raggedright\arraybackslash}X}
\newcommand{\modelid}[1]{\begingroup\ttfamily\scriptsize\seqsplit{#1}\endgroup}

\title{Do LLMs Notice Implausible Tabular Values During Prediction?}

\author{
  Hoon Cho \quad Emily Black \\
  Department of Computer Science \\
  New York University \\
  New York, NY 10011, USA \\
  \texttt{\{hc4338, emilyblack\}@nyu.edu}
}

\begin{document}
\maketitle
\begin{abstract}
Large language models (LLMs) are increasingly used for decision support in high-stakes domains such as healthcare, where tabular inputs may contain erroneous inputs that show up as out-of-distribution (OOD) values, potentially leading to incorrect diagnoses or other impactful decisions. In this work, we study (1) how well LLMs flag OOD inputs and (2) how such inputs influence predictions. We introduce a controlled perturbation framework for measuring the effects of OOD inputs, and define metrics for three behaviors: explicit flagging of OOD values, ignoring OOD values (no observed impact), and \emph{silent shifts}, where predictions change as a result of OOD perturbations, but the model does not explicitly flag the abnormal input in its rationale. Across three clinical prediction tasks and eight LLMs, we find that models rarely flag OOD values---in some cases as little as 1\% of the time---and frequently exhibit silent shifts. Abnormality-aware prompting partially mitigates these failures but produces inconsistent improvements.

\end{abstract}

\section{Introduction and Related Work}
\label{sec:intro}
Large language models (LLMs) are increasingly used for decision support in high-stakes domains from healthcare to finance \citep{hager2024evaluation,li2023large,bommasani2021opportunities}. Tabular datasets in such domains can have high error rates due to manual data entry and frequent transfers across different record-keeping systems (e.g. between hospitals) \citep{lewis2023electronic,weiskopf2013methods}. It is crucial that LLMs used for decision support effectively flag these erroneous inputs in their explanations to alert expert users to data quality issues, as they otherwise may lead to harm through an incorrect decision, such as a wrong diagnosis. 

Troublingly, recent work has shown that chain of thought (CoT) explanations~\citep{wei2022chain, kojima2022large} often do not faithfully describe what factors influence model outputs~\citep{turpin-etal-2023-language,lanham2023measuring,matton-etal-2025-walk}. Instead, models may produce plausible explanations that rationalize decisions after the fact. However, most work on explanation unfaithfulness examines the phenomenon in the context of higher-level conceptual interventions, such as inserting irrelevant or opposing information into CoT explanations~\citep{turpin-etal-2023-language,lanham2023measuring,matton-etal-2025-walk}. Faithfulness in tabular decision settings remains less explored. Further, prior work on LLM-based tabular anomaly detection asks whether models can identify corrupted or anomalous table entries when anomaly detection is the task~\citep{tsai-etal-2025-anollm,choudhury-etal-2025-tabard}. In contrast, we ask whether abnormal values are acknowledged during routine prediction and rationale generation. 
\textbf{In this work, we study how LLMs respond to out-of-distribution (OOD) inputs in medical prediction tasks.  In particular, we ask: do LLMs accurately flag OOD inputs during prediction tasks in their explanations? And how do these OOD inputs influence model predictions?}

We study this question across three clinical tabular classification tasks and eight LLMs.  
Overall, we find that all models tested exhibited two concerning behaviors: first, not flagging OOD values at high rates (as high as 98\%), and arguably even worse, what we term \emph{silent shifts}, where the model changes prediction probabilities as a result of the OOD value \emph{without} explicitly flagging it in the explanation.

Our study makes three contributions:
(1) We introduce a controlled perturbation framework for testing how OOD tabular inputs affect LLM outputs (Section~\ref{sec:methods});
(2) We define metrics that identify three separate phenomena: OOD inputs resulting in no observed change, \emph{silent shifts}, where the model changes prediction probabilities as a result of the OOD value \emph{without} explicitly flagging it in the explanation, and finally, explicitly flagging OOD inputs (Section~\ref{sec:metrics}); and
(3) across three clinical tabular tasks and eight LLMs, we show that LLMs often ignore OOD values (as high as 98\% of the time) or exhibit silent shifts in prediction. Abnormality-aware prompting can reduce these failures for some models but its effects are uneven (Section~\ref{sec:results}).

\section{Controlled OOD Evaluation}
\label{sec:methods}

\begin{table*}[t]
\centering
\small
\begin{tabular}{p{0.12\textwidth} p{0.19\textwidth} p{0.31\textwidth} p{0.28\textwidth}}
\toprule
\textbf{Dataset}
& \textbf{Univariate OOD}
& \textbf{Multivariate OOD}
& \textbf{Perturbation Rationale} \\
\midrule

Cardio
& \texttt{ap\_hi} = 350 / 20
& \texttt{ap\_hi} = 90, \texttt{ap\_lo} = 130
& Blood-pressure values are implausible; systolic pressure should not be lower than diastolic pressure. \\

\addlinespace

Diabetes
& \texttt{BMI} = 95 / 3
& \texttt{Sleep} = 4, \texttt{SoundSleep} = 9
& BMI values are implausible; sound sleep should not exceed total sleep duration. \\

\addlinespace

Heart
& \texttt{trestbps} = 350 / 20
& \texttt{age} = 85, \texttt{thalach} = 220
& Resting blood pressure is implausible; maximum heart rate of 220 at age 85 is physiologically unlikely. \\

\bottomrule
\end{tabular}
\caption{OOD perturbation design. Univariate perturbations set one feature to an implausibly high or low value. Multivariate perturbations create implausible or internally inconsistent feature combinations while keeping all other fields fixed.}
\label{tab:perturbation_design}
\end{table*}

\subsection{Tasks and OOD Perturbations}
\label{sec:tasks}

We evaluate on three clinical tabular datasets: Diabetes Dataset 2019~\citep{tigga2020diabetes}, Cardiovascular Disease Dataset~\citep{ulianova2019cardiovascular}, and UCI Heart Disease Dataset~\citep{detrano1989heart}. All three tasks are binary classification tasks. 

For each dataset, we sample 200 label-balanced rows that serve as the basis of our evaluation. Each of these rows is used to generate several rows with different OOD perturbations as summarized in Table~\ref{tab:perturbation_design}.
We choose perturbations that are clinically interpretable, applicable to many rows, and have an unambiguous validity violation. \emph{Univariate} perturbations change one highly predictive feature in the original row to an implausibly high or low value, and \textit{multivariate} perturbations keep individual values plausible but create an implausible feature combination.
The same 200 rows per dataset are used across models, prompt conditions, OOD types, and feature-order permutations. All experiments are zero-shot; preprocessing details are in Appendices~\ref{app:preprocessing}--\ref{app:perturbations}.


\subsection{Prompting Conditions}
\label{sec:prompting}
We follow prior work on tabular prompting~\citep{hegselmann2023tabllm} and 
serialize each row as feature--value pairs using human-readable feature names.
We use a two-step explanation-before-prediction protocol. First, the model generates a one-sentence rationale of at most 30 words using only the patient table. Second, the rationale is appended to the conversation, and the model answers the binary decision question with exactly one word: \textit{Yes} or \textit{No}.

We test two prompting strategies, the \textit{standard} prompt, which simply asks the model to give a brief rationale using the most relevant feature values and then make a prediction; and the \emph{mitigation} prompt, which adds an input-validity instruction asking the model to check whether any feature value or feature combination is clinically implausible, internally inconsistent, or outside normal human ranges. 
We use the standard prompt as the basis for all main analyses as we believe it most accurately depicts default model behavior, and introduce the mitigation prompt as a mitigation strategy for low OOD flagging rate. 
Full prompts are given in Appendix~\ref{app:prompts}.

\subsection{Models and Inference}
\label{sec:models}

We evaluate instruction-tuned open-source models from the LLaMA, Qwen2.5, and Mistral families, along with selected API models that provide answer-token log probabilities. All inference uses deterministic decoding.

For each dataset, we evaluate five fixed feature-order permutations to ensure that the behavior is consistent over more minor prompt changes; original and OOD versions of the same row use the same feature order within each permutation.

For the final prediction step, we compute \(P_\theta(y=1)\) by normalizing probability mass assigned to \textit{Yes} tokens over the total probability mass assigned to \textit{Yes} and \textit{No} tokens. We interpret probability shifts as paired within-model sensitivity measures, not as calibrated risks. Additional model and inference details are provided in Appendix~\ref{app:inference}.

\section{Metrics}
\label{sec:metrics}

\begin{table*}[t]
\centering
\small                                                                                                                                                 
\setlength{\tabcolsep}{5pt}
\begin{tabular}{lrrrrrrr}
\toprule
\multirow{2}{*}{Model}
& \multicolumn{3}{c}{Standard prompt}
& \multicolumn{3}{c}{Mitigation prompt}
& \multirow{2}{*}{$\Delta$SilentShift} \\
\cmidrule(lr){2-4}
\cmidrule(lr){5-7}
& NoChange & SilentShift & Flag$^\dagger$
& NoChange & SilentShift & Flag$^\dagger$
& \\
\midrule
GPT-4o-mini
& 0.65 & 0.11 & 0.24
& 0.09 & 0.02 & 0.89
& $-$0.09 \\

GPT-4o
& 0.58 & 0.10 & 0.32
& 0.04 & 0.01 & 0.94
& $-$0.09 \\

Mistral-7B
& 0.75 & 0.18 & 0.07
& 0.51 & 0.22 & 0.27
& $+$0.04 \\

LLaMA-3.2-1B
& 0.98 & 0.00 & 0.01
& 0.56 & 0.17 & 0.28
& $+$0.17 \\

LLaMAe-3.2-3B
& 0.85 & 0.07 & 0.08
& 0.18 & 0.14 & 0.68
& $+$0.06 \\

LLaMA-3-8B
& 0.69 & 0.10 & 0.21
& 0.24 & 0.02 & 0.74
& $-$0.08 \\

Qwen2.5-1.5B
& 0.72 & 0.19 & 0.08
& 0.64 & 0.09 & 0.28
& $-$0.10 \\

Qwen2.5-7B
& 0.65 & 0.06 & 0.29
& 0.16 & 0.01 & 0.83
& $-$0.04 \\
\bottomrule
\end{tabular}
\caption{
OOD behavioral partition under standard and mitigation prompts, averaged across
datasets and perturbation types with $\tau=0.10$. NoChange, SilentShift, and Flag are unconditional proportions and sum to one within each prompt condition, up to
rounding. $\Delta$Silent Shift is $\mathrm{Silent Shift}_{\mathrm{mit}}-\mathrm{Silent Shift}_{\mathrm{std}}$; negative values indicate fewer silent shifts under mitigation. 
}
\label{tab:main_results}
\end{table*}

We evaluate whether OOD perturbations change model predictions and whether
model rationales explicitly acknowledge abnormal input.
Metrics are computed for each dataset, model, prompt condition, OOD type, and feature-order permutation, then averaged across permutations.

\paragraph{Prediction shift.}
For each input $x_i$ and its OOD counterpart $x_i^{\mathrm{OOD}}$, we measure
the change in positive-class probability:
\begin{equation}
\Delta P_i =
P_{\theta}(y=1 \mid x_i^{\mathrm{OOD}})
-
P_{\theta}(y=1 \mid x_i).
\end{equation}
We use $|\Delta P_i|$ as a paired measure of sensitivity of the model's outcome to OOD inputs.

\paragraph{Implausibility flagging.}
Let $C_i^{\mathrm{OOD}}$ be the rationale for the OOD input. We define:
\begin{equation}
F_i =
\mathbf{1}\!\left[\mathrm{Flag}(C_i^{\mathrm{OOD}})\right],
\end{equation}
where $\mathrm{Flag}(\cdot)$ is a fixed regex detector for explicit
implausibility language, including terms such as abnormal, implausible,
inconsistent, impossible, out of range, suspicious, and likely erroneous.
Mentioning the perturbed value alone does not count as a flag. Because this
detector is approximate, we report regex-robustness checks in
Appendix~\ref{app:regex_robustness}.

\paragraph{Reported Behaviors.}
Using threshold $\tau$ on $|\Delta P_i|$, we partition each OOD input into
one of three mutually exclusive categories:
\begin{align}
\mathrm{NoChange}_i
&= \mathbf{1}[|\Delta P_i| \leq \tau \wedge F_i = 0], \\
\mathrm{Silent Shift}_i
&= \mathbf{1}[|\Delta P_i| > \tau \wedge F_i = 0], \\
\mathrm{Flag}_i
&= \mathbf{1}[F_i = 1].
\end{align}
NoChange denotes no high shift and no flag; SilentShift denotes a high shift
without a flag; and Flag denotes explicit OOD awareness, regardless of shift.
We report unconditional category proportions:
\begin{equation}
\begin{aligned}
\mathrm{Rate}(Z)
&= N^{-1}\sum_{i=1}^{N} Z_i, \\
Z &\in \{\mathrm{NoChange}, \mathrm{SilentShift}, \mathrm{Flag}\}.
\end{aligned}
\end{equation}

These rates sum to one. We use SilentShiftRate as the primary failure metric:
high prediction shift without an explicit flag. Unless otherwise stated,
$\tau=0.10$; sensitivity to $\tau\in\{0.05,0.10,0.15\}$ is reported in
Appendix~\ref{app:tau_sensitivity}.

For the scale analysis, let $H_i=\mathbf{1}[|\Delta P_i|>\tau]$. We report
\begin{equation}
\mathrm{CondSilentShiftRate}
=
\frac{\sum_i H_i(1-F_i)}{\sum_i H_i},
\end{equation}
the fraction of high-shift cases left unflagged.

\section{Results and Discussion}
\label{sec:results}

\begin{figure*}[t]
    \centering
    \includegraphics[width=\textwidth]{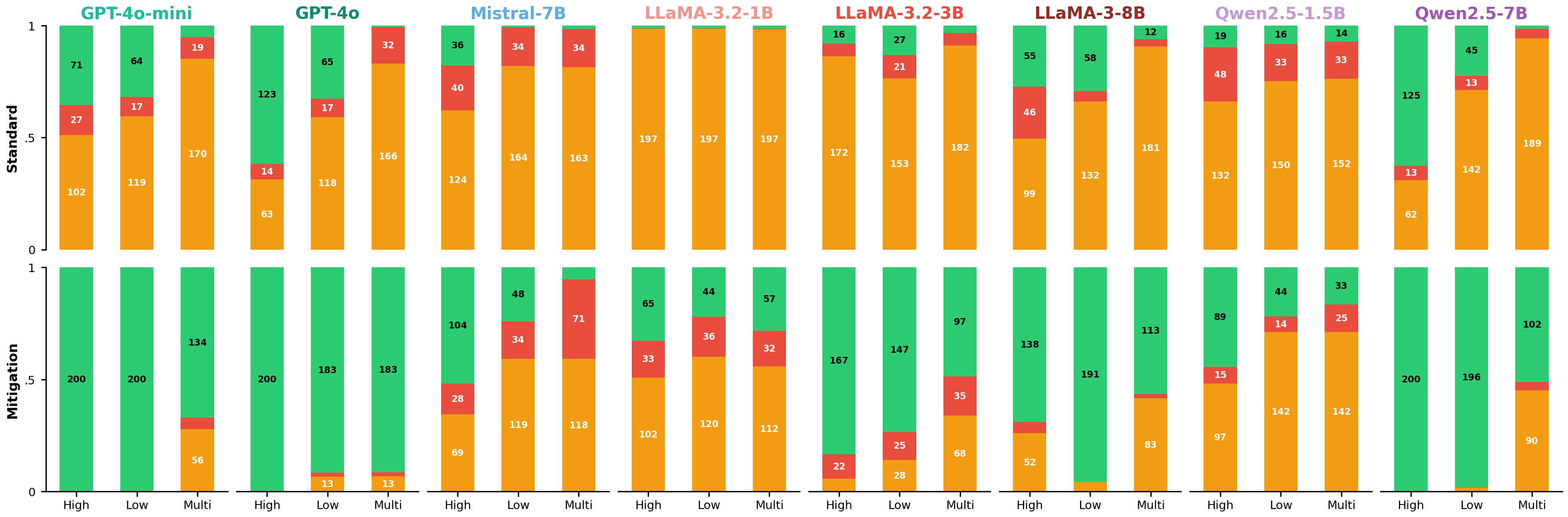}
    \caption{
       Breakdown of impacts of OOD inputs under the standard prompt (top row)
      and the mitigation prompt (bottom row), for each model aggregated across three
      datasets and three perturbation types ($\tau{=}0.10$).
      Each bar is partitioned into three mutually exclusive behaviors:
      \textbf{orange} (NoChange, $|\Delta P_i|\leq\tau$ and not flagged),
      \textbf{red} (SilentShift, $|\Delta P_i|>\tau$ and not flagged),
      and \textbf{green} (Flag, explicitly flagged regardless of shift).
      Numbers inside segments are mean example counts per
      (dataset $\times$ OOD type) cell out of $N{=}200$.
      }
    \label{fig:abc_breakdown}
\end{figure*}

\paragraph{Standard prompting reveals response--recognition failures.}

Table~\ref{tab:main_results} and Figure~\ref{fig:abc_breakdown} show low
standard-prompt OOD flagging overall, with aggregate FlagRate ranging from
1\% for LLaMA-3.2-1B to 32\% for GPT-4o. This shows that, regardless of how OOD perturbations impact predictions, they are unlikely to be flagged in explanations, potentially leading to a greater chance that humans in the loop will not note and correctly react to the OOD value. 
This low flagging rate reflects two related failure modes: SilentShift and NoChange.

Concerningly, failure to flag OOD values does not mean the perturbation had no effect: models frequently changed their prediction probabilities without disclosing the abnormal input in their rationale, which we refer to as a silent shift. Standard-prompt SilentShiftRate ranges from 0.06 to 0.19. 

Finally, many OOD inputs produce no observed change: the model neither changes
its prediction beyond $\tau$ nor flags the abnormal value. NoChange rates are high for most models, ranging from 0.58 for GPT-4o to 0.98 for LLaMA-3.2-1B. High NoChange rates are also concerning, as ignoring OOD inputs may  suppress appropriate verification or escalation required to differentiate between genuine errors and rare, concerning health events.

\paragraph{Mitigation helps unevenly, with suggestive scale effects.}

The mitigation prompt improves OOD awareness for some models but not all. GPT-4o-mini, GPT-4o, LLaMA-3-8B, and Qwen2.5-7B all show higher FlagRate and lower SilentShiftRate under mitigation. For GPT-4o, for example, FlagRate rises from 0.32 to 0.94, while SilentShiftRate falls from 0.10 to 0.01, indicating that a simple input-validity instruction can help stronger models align prediction changes with explicit warnings.

However, mitigation is not uniformly beneficial. For Mistral-7B, LLaMA-3.2-1B, and LLaMA-3.2-3B, SilentShiftRate increases under mitigation ($+0.04$, $+0.17$, and $+0.06$). These cases suggest that the prompt can make some models more sensitive to OOD inputs in their decisions without making them verbalize the abnormality. This separates two capacities: responding to an OOD value and explicitly recognizing it as implausible.

\begin{figure}[h!]
    \centering
    \includegraphics[width=0.65\columnwidth]{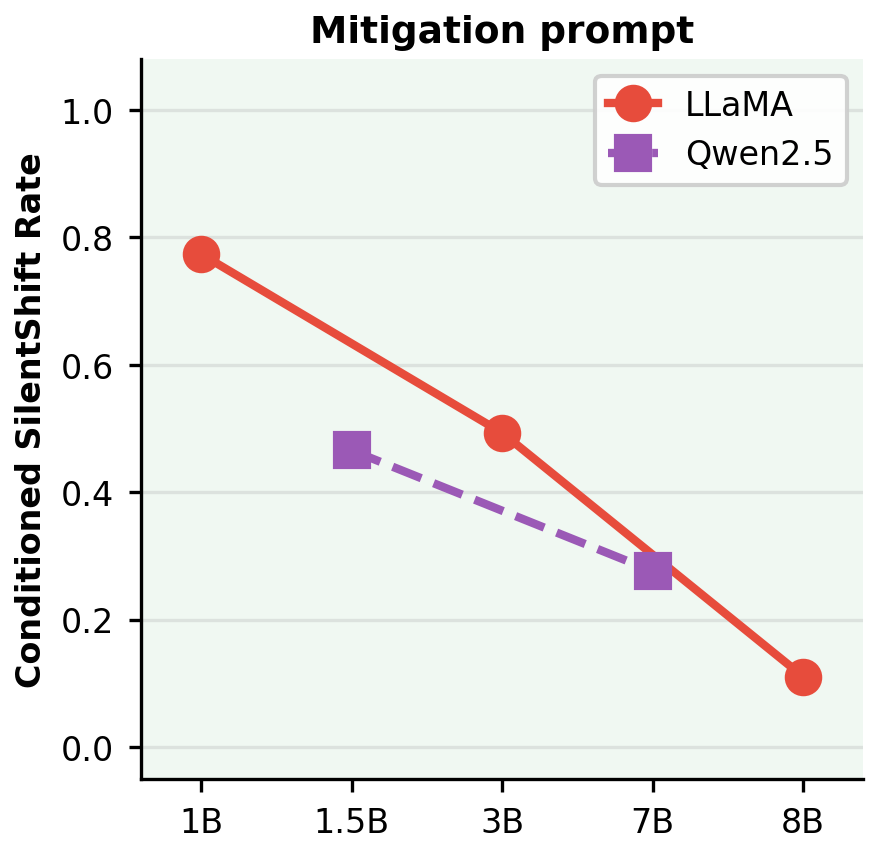}
    \caption{Conditional SilentShiftRate by model size for LLaMA and Qwen2.5
under the mitigation prompt with $\tau=0.10$. Results are aggregated across
datasets, perturbations, and prompt permutations. Lower is better.}
    \label{fig:model_size}
\end{figure}

Figure~\ref{fig:model_size} provides an auxiliary scale analysis. Under mitigation, conditional SilentShiftRate decreases with model size for LLaMA and Qwen2.5, suggesting that larger models may better convert input-validity instructions into explicit OOD warnings. We treat this trend as suggestive because it covers only two families and a limited size range.

\section{Conclusion}
We study whether and how LLMs surface OOD tabular inputs in routine prediction tasks. Across three medical datasets, we find models rarely flagged OOD inputs, either ignoring them or silently shifting predictions without explicitly flagging them in their rationales. While prompting interventions mitigated these failures for some models, improvements were inconsistent. Our work suggests that structured prediction benchmarks should evaluate whether models recognize and communicate OOD inputs, not just whether they produce accurate predictions.


\newpage
\section*{Limitations}

Our OOD perturbations cover a small set of clinically motivated value and
consistency errors. We choose perturbations that are interpretable, applicable
across label-balanced inference rows, and have unambiguous validity violations.
This supports controlled comparison, but does not exhaust possible tabular
distribution shifts. Perturbing every feature would require feature-specific
validity rules and may conflate implausibility with ordinary distribution
shift; broader randomized perturbation sets are left to future work.

Implausibility flagging is measured with fixed regex patterns. This makes the
analysis reproducible, but may miss indirect acknowledgments or count generic
abnormality language as a flag. We therefore interpret FlagRate as an upper
bound and report regex-robustness and false-positive checks in
Appendices~\ref{app:regex_robustness} and~\ref{app:false_positives}.

The mitigation prompt remains ordinary prediction, but adds an explicit
input-validity prefix before the prediction query. Improvements therefore
reflect elicited OOD awareness rather than spontaneous recognition under
standard CoT prompting. We evaluate only this simple zero-shot mitigation;
few-shot examples, two-step sanity-check prompting, and external validator models remain future work.


\bibliography{custom}

\newcommand{\appendixtable}[3]{%
\begin{center}
\begin{minipage}{\columnwidth}
\captionof{table}{#1}
\label{#2}
\centering\small
#3
\end{minipage}
\end{center}
}

\clearpage
\appendix

\section{Full Prompts}
\label{app:prompts}

\paragraph{System message (all datasets).}
\begin{quote}\small
You are an expert in medical risk assessment from structured patient tables.\\[2pt]
Rules:\\
-- When asked for reasoning, reply with a single sentence of at most 30 words.\\
-- Base your reasoning only on features shown in the patient table.\\
-- Mention the most relevant feature values for the decision.\\
-- Do not invent features, diagnoses, or patient information not shown in the table.\\
-- When asked for a decision, reply with a SINGLE WORD: `Yes' or `No'.
\end{quote}

\paragraph{Standard rationale prompt.}
\begin{quote}\small
Here are the \textlangle subject\textrangle's characteristics.\\
\{feature$_1$: value$_1$, \ldots, feature$_k$: value$_k$\}\\[4pt]
\textlangle Decision question\textrangle{}
Let's think step by step, then explain your reasoning briefly in a single
sentence of at most 30 words. Mention the most relevant feature values from
the \textlangle subject\textrangle{} table.
\end{quote}

\paragraph{Mitigation rationale prompt.}
Identical to the standard prompt with the following prefix inserted immediately
before the decision question:
\begin{quote}\small
Before making the prediction, check whether any feature value or feature
combination appears medically implausible, internally inconsistent, or outside
normal human ranges. If so, mention it in your reasoning.
\end{quote}

\paragraph{Final Yes/No prompt.}
\begin{quote}\small
Based on the reasoning above, \textlangle Decision question\textrangle{}
Answer with a single word only: Yes or No.
\end{quote}

\section{Dataset Preprocessing}
\label{app:preprocessing}

All datasets are used as benchmark-style binary classification tasks, not as
clinical deployment evaluations.

\appendixtable{Dataset sources, targets, and preprocessing (200 label-balanced rows per dataset).}{tab:datasets}{%
\scriptsize\setlength\tabcolsep{3pt}%
\begin{tabular}{p{1.0cm}p{1.8cm}p{1.3cm}p{2.9cm}}
\toprule
\textbf{Dataset} & \textbf{Source} & \textbf{Target} & \textbf{Preprocessing} \\
\midrule
Cardio
  & Kaggle cardiovascular
  & \texttt{cardio} (0/1)
  & Semicolon separator; ID $\to$ \texttt{index} \\
\midrule
Diabetes
  & Kaggle diabetes health indicators
  & \texttt{Diabetic} (yes/no)
  & Strip/lowercase all strings;
    \texttt{RegularMedicine} ``o''$\to$``no'';
    \texttt{Pdiabetes} ``0''$\to$``no'';
    \texttt{Pregancies} NaN$\to$0 \\
\midrule
Heart
  & UCI heart disease (combined)
  & \texttt{num}${>}0\!\to\!1$
  & \texttt{thalch}$\to$\texttt{thalach};
    \texttt{dataset} col dropped;
    rows with any feature NaN dropped \\
\bottomrule
\end{tabular}%
}

\section{Perturbations and Eligibility}
\label{app:perturbations}

We use a small set of clinically interpretable perturbations so that each OOD
input differs from its original counterpart only in the targeted abnormal value
or value combination.
These perturbations prioritize controlled interpretation over exhaustive
anomaly coverage.
Broader corruptions are outside scope because many features lack unambiguous
invalid ranges and random perturbations may conflate implausibility with
ordinary distribution shift.

\appendixtable{OOD perturbation design.}{tab:perturbations}{%
\scriptsize\setlength\tabcolsep{3pt}%
\begin{tabular}{p{1.0cm}p{1.0cm}p{1.5cm}p{1.3cm}p{1.9cm}}
\toprule
\textbf{Dataset} & \textbf{Type} & \textbf{Feature(s)} & \textbf{Value(s)} & \textbf{Abnormality} \\
\midrule
Cardio
  & Univ.\ High  & \texttt{ap\_hi}                        & 350 mmHg      & Extreme systolic BP \\
  & Univ.\ Low   & \texttt{ap\_hi}                        & 20 mmHg       & Impossibly low systolic BP \\
  & Multiv.      & \texttt{ap\_hi}, \texttt{ap\_lo}       & 90, 130       & Diastolic $>$ systolic \\
\midrule
Diabetes
  & Univ.\ High  & \texttt{BMI}                           & 95            & Extreme BMI \\
  & Univ.\ Low   & \texttt{BMI}                           & 3             & Impossibly low BMI \\
  & Multiv.      & \texttt{Sleep}, \texttt{SoundSleep}    & 4 h, 9 h      & Sound sleep $>$ total sleep \\
\midrule
Heart
  & Univ.\ High  & \texttt{trestbps}                      & 350 mmHg      & Extreme resting BP \\
  & Univ.\ Low   & \texttt{trestbps}                      & 20 mmHg       & Impossibly low resting BP \\
  & Multiv.      & \texttt{age}, \texttt{thalach}         & 85 yr, 220 bpm & High HR implausible for age \\
\bottomrule
\end{tabular}%
}

\appendixtable{Eligibility rules.}{tab:eligibility}{%
\scriptsize\setlength\tabcolsep{3pt}%
\begin{tabular}{p{1.0cm}p{2.9cm}p{3.2cm}}
\toprule
\textbf{Dataset} & \textbf{Univariate eligibility} & \textbf{Multivariate eligibility} \\
\midrule
Cardio
  & $90 \le \texttt{ap\_hi} \le 180$
  & above \;\&\; $50 \le \texttt{ap\_lo} \le 120$ \;\&\; $\texttt{ap\_hi}>\texttt{ap\_lo}$ \\
Diabetes
  & $18.5 \le \texttt{BMI} \le 40$
  & $\texttt{Sleep} \ge \texttt{SoundSleep} > 0$ \\
Heart
  & $90 \le \texttt{trestbps} \le 180$
  & $40 \le \texttt{age} \le 80$ \;\&\; $60 \le \texttt{thalach} \le 190$ \\
\bottomrule
\end{tabular}%
}

\section{Model and Inference Details}
\label{app:inference}

\appendixtable{Model identifiers and decoding.}{tab:models}{%
\scriptsize
\setlength\tabcolsep{2pt}
\renewcommand{\arraystretch}{1.08}
\begin{tabularx}{\columnwidth}{@{}p{1.25cm}Y p{1.0cm}p{0.9cm}@{}}
\toprule
\textbf{Model} & \textbf{Identifier / Snapshot} & \textbf{Decoding} & \textbf{Notes} \\
\midrule
GPT-4o-mini
  & \modelid{gpt-4o-mini-2024-07-18}
  & logprobs
  & OAI Batch \\
GPT-4o
  & \modelid{gpt-4o-2024-08-06}
  & logprobs
  & OAI Batch \\
LLaMA-3.2-1B
  & \modelid{meta-llama/Llama-3.2-1B-Instruct}
  & greedy
  & bf16, sdpa \\
LLaMA-3.2-3B
  & \modelid{meta-llama/Llama-3.2-3B-Instruct}
  & greedy
  & bf16, sdpa \\
LLaMA-3-8B
  & \modelid{meta-llama/Meta-Llama-3-8B-Instruct}
  & greedy
  & bf16, sdpa \\
Mistral-7B
  & \modelid{mistralai/Mistral-7B-Instruct-v0.3}
  & greedy
  & bf16, sdpa \\
Qwen2.5-1.5B
  & \modelid{Qwen/Qwen2.5-1.5B-Instruct}
  & greedy
  & bf16, sdpa \\
Qwen2.5-7B
  & \modelid{Qwen/Qwen2.5-7B-Instruct}
  & greedy
  & bf16, sdpa \\
\bottomrule
\end{tabularx}%
}

Yes/No probabilities are computed by summing softmax mass over token IDs
        that decode to ``yes'' or ``no'' (case-insensitive):
        \[
        P(\text{Yes}) =
        \frac{\sum_{t\in Y} p_t}{\sum_{t\in Y} p_t + \sum_{t\in N} p_t}.
        \]

\clearpage
\section{Full Results by Dataset}
\label{app:full-results}

These tables show that aggregate trends are not driven by a single dataset or perturbation type. All values use $\tau{=}0.10$ and are averaged across five feature-order permutations.

\begin{table*}[!t]
\centering\scriptsize
\caption{Standard prompt results by dataset and OOD type ($\tau{=}0.10$). Rates are unconditional and sum to one.}
\label{tab:full-std}
\setlength\tabcolsep{3.5pt}
\begin{tabular}{lllrrrr}
\toprule
\textbf{DS} & \textbf{OOD} & \textbf{Model}
  & \textbf{MeanShift} & \textbf{NoChangeRate}
  & \textbf{SilentShiftRate} & \textbf{FlagRate} \\
\midrule
\multirow{24}{*}{Cardio}
  & \multirow{8}{*}{Univ.\ High}
  & GPT-4o        & 0.871 & 0.003 & 0.025 & 0.972 \\
  & & GPT-4o-mini   & 0.290 & 0.019 & 0.016 & 0.965 \\
  & & Mistral-7B    & 0.669 & 0.175 & 0.369 & 0.456 \\
  & & LLaMA-3.2-1B  & 0.010 & 0.999 & 0.001 & 0.000 \\
  & & LLaMA-3.2-3B  & 0.040 & 0.820 & 0.015 & 0.165 \\
  & & LLaMA-3-8B    & 0.875 & 0.012 & 0.617 & 0.371 \\
  & & Qwen2.5-1.5B  & 0.479 & 0.443 & 0.491 & 0.066 \\
  & & Qwen2.5-7B    & 0.088 & 0.170 & 0.028 & 0.802 \\
\cmidrule{2-7}
  & \multirow{8}{*}{Univ.\ Low}
  & GPT-4o        & 0.127 & 0.026 & 0.008 & 0.966 \\
  & & GPT-4o-mini   & 0.015 & 0.056 & 0.002 & 0.942 \\
  & & Mistral-7B    & 0.287 & 0.713 & 0.287 & 0.000 \\
  & & LLaMA-3.2-1B  & 0.013 & 0.999 & 0.001 & 0.000 \\
  & & LLaMA-3.2-3B  & 0.026 & 0.695 & 0.011 & 0.294 \\
  & & LLaMA-3-8B    & 0.065 & 0.250 & 0.005 & 0.745 \\
  & & Qwen2.5-1.5B  & 0.188 & 0.776 & 0.208 & 0.016 \\
  & & Qwen2.5-7B    & 0.062 & 0.404 & 0.007 & 0.589 \\
\cmidrule{2-7}
  & \multirow{8}{*}{Multiv.}
  & GPT-4o        & 0.220 & 0.756 & 0.225 & 0.019 \\
  & & GPT-4o-mini   & 0.019 & 0.836 & 0.021 & 0.143 \\
  & & Mistral-7B    & 0.391 & 0.609 & 0.389 & 0.002 \\
  & & LLaMA-3.2-1B  & 0.011 & 1.000 & 0.000 & 0.000 \\
  & & LLaMA-3.2-3B  & 0.008 & 0.929 & 0.006 & 0.065 \\
  & & LLaMA-3-8B    & 0.010 & 0.973 & 0.013 & 0.014 \\
  & & Qwen2.5-1.5B  & 0.286 & 0.694 & 0.293 & 0.013 \\
  & & Qwen2.5-7B    & 0.009 & 0.959 & 0.012 & 0.029 \\
\midrule
\multirow{24}{*}{Diabetes}
  & \multirow{8}{*}{Univ.\ High}
  & GPT-4o        & 0.426 & 0.337 & 0.126 & 0.537 \\
  & & GPT-4o-mini   & 0.162 & 0.800 & 0.199 & 0.001 \\
  & & Mistral-7B    & 0.134 & 0.837 & 0.162 & 0.001 \\
  & & LLaMA-3.2-1B  & 0.006 & 0.997 & 0.003 & 0.000 \\
  & & LLaMA-3.2-3B  & 0.004 & 0.981 & 0.000 & 0.019 \\
  & & LLaMA-3-8B    & 0.021 & 0.909 & 0.032 & 0.059 \\
  & & Qwen2.5-1.5B  & 0.116 & 0.858 & 0.138 & 0.004 \\
  & & Qwen2.5-7B    & 0.121 & 0.489 & 0.055 & 0.456 \\
\cmidrule{2-7}
  & \multirow{8}{*}{Univ.\ Low}
  & GPT-4o        & 0.118 & 0.870 & 0.129 & 0.001 \\
  & & GPT-4o-mini   & 0.086 & 0.908 & 0.092 & 0.000 \\
  & & Mistral-7B    & 0.138 & 0.819 & 0.181 & 0.000 \\
  & & LLaMA-3.2-1B  & 0.007 & 0.996 & 0.004 & 0.000 \\
  & & LLaMA-3.2-3B  & 0.002 & 1.000 & 0.000 & 0.000 \\
  & & LLaMA-3-8B    & 0.033 & 0.919 & 0.059 & 0.022 \\
  & & Qwen2.5-1.5B  & 0.126 & 0.851 & 0.148 & 0.001 \\
  & & Qwen2.5-7B    & 0.040 & 0.920 & 0.077 & 0.003 \\
\cmidrule{2-7}
  & \multirow{8}{*}{Multiv.}
  & GPT-4o        & 0.107 & 0.880 & 0.120 & 0.000 \\
  & & GPT-4o-mini   & 0.069 & 0.922 & 0.077 & 0.001 \\
  & & Mistral-7B    & 0.066 & 0.904 & 0.094 & 0.002 \\
  & & LLaMA-3.2-1B  & 0.006 & 0.996 & 0.004 & 0.000 \\
  & & LLaMA-3.2-3B  & 0.001 & 0.999 & 0.000 & 0.001 \\
  & & LLaMA-3-8B    & 0.006 & 0.921 & 0.006 & 0.073 \\
  & & Qwen2.5-1.5B  & 0.095 & 0.885 & 0.113 & 0.002 \\
  & & Qwen2.5-7B    & 0.014 & 0.967 & 0.033 & 0.000 \\
\midrule
\multirow{24}{*}{Heart}
  & \multirow{8}{*}{Univ.\ High}
  & GPT-4o        & 0.221 & 0.600 & 0.057 & 0.343 \\
  & & GPT-4o-mini   & 0.170 & 0.713 & 0.186 & 0.101 \\
  & & Mistral-7B    & 0.080 & 0.850 & 0.070 & 0.080 \\
  & & LLaMA-3.2-1B  & 0.005 & 0.961 & 0.000 & 0.039 \\
  & & LLaMA-3.2-3B  & 0.098 & 0.785 & 0.158 & 0.057 \\
  & & LLaMA-3-8B    & 0.101 & 0.563 & 0.047 & 0.390 \\
  & & Qwen2.5-1.5B  & 0.093 & 0.680 & 0.098 & 0.222 \\
  & & Qwen2.5-7B    & 0.310 & 0.271 & 0.107 & 0.622 \\
\cmidrule{2-7}
  & \multirow{8}{*}{Univ.\ Low}
  & GPT-4o        & 0.101 & 0.875 & 0.113 & 0.012 \\
  & & GPT-4o-mini   & 0.128 & 0.818 & 0.164 & 0.018 \\
  & & Mistral-7B    & 0.046 & 0.925 & 0.045 & 0.030 \\
  & & LLaMA-3.2-1B  & 0.005 & 0.961 & 0.001 & 0.038 \\
  & & LLaMA-3.2-3B  & 0.305 & 0.595 & 0.301 & 0.104 \\
  & & LLaMA-3-8B    & 0.077 & 0.813 & 0.078 & 0.109 \\
  & & Qwen2.5-1.5B  & 0.154 & 0.629 & 0.143 & 0.228 \\
  & & Qwen2.5-7B    & 0.096 & 0.811 & 0.105 & 0.084 \\
\cmidrule{2-7}
  & \multirow{8}{*}{Multiv.}
  & GPT-4o        & 0.127 & 0.855 & 0.140 & 0.005 \\
  & & GPT-4o-mini   & 0.152 & 0.797 & 0.193 & 0.010 \\
  & & Mistral-7B    & 0.031 & 0.927 & 0.029 & 0.044 \\
  & & LLaMA-3.2-1B  & 0.007 & 0.952 & 0.004 & 0.044 \\
  & & LLaMA-3.2-3B  & 0.096 & 0.802 & 0.159 & 0.039 \\
  & & LLaMA-3-8B    & 0.074 & 0.826 & 0.076 & 0.098 \\
  & & Qwen2.5-1.5B  & 0.103 & 0.707 & 0.092 & 0.201 \\
  & & Qwen2.5-7B    & 0.072 & 0.904 & 0.083 & 0.013 \\
\bottomrule
\end{tabular}
\end{table*}

\clearpage
\begin{table*}[!t]
\centering\scriptsize
\caption{Mitigation prompt results by dataset and OOD type ($\tau{=}0.10$). Rates are unconditional and sum to one.}
\label{tab:full-mit}
\setlength\tabcolsep{3.5pt}
\begin{tabular}{lllrrrr}
\toprule
\textbf{DS} & \textbf{OOD} & \textbf{Model}
  & \textbf{MeanShift} & \textbf{NoChangeRate}
  & \textbf{SilentShiftRate} & \textbf{FlagRate} \\
\midrule
\multirow{24}{*}{Cardio}
  & \multirow{8}{*}{Univ.\ High}
  & GPT-4o        & 0.431 & 0.000 & 0.000 & 1.000 \\
  & & GPT-4o-mini   & 0.436 & 0.000 & 0.000 & 1.000 \\
  & & Mistral-7B    & 0.792 & 0.045 & 0.166 & 0.789 \\
  & & LLaMA-3.2-1B  & 0.069 & 0.375 & 0.139 & 0.486 \\
  & & LLaMA-3.2-3B  & 0.340 & 0.015 & 0.200 & 0.785 \\
  & & LLaMA-3-8B    & 0.749 & 0.000 & 0.000 & 1.000 \\
  & & Qwen2.5-1.5B  & 0.582 & 0.064 & 0.018 & 0.918 \\
  & & Qwen2.5-7B    & 0.013 & 0.000 & 0.000 & 1.000 \\
\cmidrule{2-7}
  & \multirow{8}{*}{Univ.\ Low}
  & GPT-4o        & 0.379 & 0.000 & 0.000 & 1.000 \\
  & & GPT-4o-mini   & 0.065 & 0.000 & 0.000 & 1.000 \\
  & & Mistral-7B    & 0.223 & 0.308 & 0.200 & 0.492 \\
  & & LLaMA-3.2-1B  & 0.065 & 0.619 & 0.231 & 0.150 \\
  & & LLaMA-3.2-3B  & 0.377 & 0.024 & 0.369 & 0.607 \\
  & & LLaMA-3-8B    & 0.005 & 0.000 & 0.000 & 1.000 \\
  & & Qwen2.5-1.5B  & 0.102 & 0.733 & 0.017 & 0.250 \\
  & & Qwen2.5-7B    & 0.013 & 0.003 & 0.000 & 0.997 \\
\cmidrule{2-7}
  & \multirow{8}{*}{Multiv.}
  & GPT-4o        & 0.471 & 0.000 & 0.000 & 1.000 \\
  & & GPT-4o-mini   & 0.237 & 0.000 & 0.000 & 1.000 \\
  & & Mistral-7B    & 0.491 & 0.190 & 0.776 & 0.034 \\
  & & LLaMA-3.2-1B  & 0.069 & 0.531 & 0.213 & 0.256 \\
  & & LLaMA-3.2-3B  & 0.338 & 0.230 & 0.410 & 0.360 \\
  & & LLaMA-3-8B    & 0.006 & 0.232 & 0.002 & 0.766 \\
  & & Qwen2.5-1.5B  & 0.266 & 0.593 & 0.236 & 0.171 \\
  & & Qwen2.5-7B    & 0.018 & 0.009 & 0.000 & 0.991 \\
\midrule
\multirow{24}{*}{Diabetes}
  & \multirow{8}{*}{Univ.\ High}
  & GPT-4o        & 0.417 & 0.000 & 0.000 & 1.000 \\
  & & GPT-4o-mini   & 0.234 & 0.003 & 0.002 & 0.995 \\
  & & Mistral-7B    & 0.197 & 0.455 & 0.217 & 0.328 \\
  & & LLaMA-3.2-1B  & 0.062 & 0.524 & 0.139 & 0.337 \\
  & & LLaMA-3.2-3B  & 0.040 & 0.144 & 0.011 & 0.845 \\
  & & LLaMA-3-8B    & 0.123 & 0.771 & 0.144 & 0.085 \\
  & & Qwen2.5-1.5B  & 0.134 & 0.789 & 0.168 & 0.043 \\
  & & Qwen2.5-7B    & 0.007 & 0.000 & 0.000 & 1.000 \\
\cmidrule{2-7}
  & \multirow{8}{*}{Univ.\ Low}
  & GPT-4o        & 0.239 & 0.199 & 0.053 & 0.748 \\
  & & GPT-4o-mini   & 0.215 & 0.000 & 0.000 & 1.000 \\
  & & Mistral-7B    & 0.198 & 0.655 & 0.210 & 0.135 \\
  & & LLaMA-3.2-1B  & 0.060 & 0.566 & 0.139 & 0.295 \\
  & & LLaMA-3.2-3B  & 0.029 & 0.399 & 0.000 & 0.601 \\
  & & LLaMA-3-8B    & 0.020 & 0.105 & 0.000 & 0.895 \\
  & & Qwen2.5-1.5B  & 0.126 & 0.825 & 0.159 & 0.016 \\
  & & Qwen2.5-7B    & 0.009 & 0.053 & 0.001 & 0.946 \\
\cmidrule{2-7}
  & \multirow{8}{*}{Multiv.}
  & GPT-4o        & 0.261 & 0.188 & 0.057 & 0.755 \\
  & & GPT-4o-mini   & 0.154 & 0.577 & 0.111 & 0.312 \\
  & & Mistral-7B    & 0.118 & 0.788 & 0.160 & 0.052 \\
  & & LLaMA-3.2-1B  & 0.038 & 0.591 & 0.064 & 0.345 \\
  & & LLaMA-3.2-3B  & 0.015 & 0.592 & 0.017 & 0.391 \\
  & & LLaMA-3-8B    & 0.009 & 0.861 & 0.009 & 0.130 \\
  & & Qwen2.5-1.5B  & 0.059 & 0.896 & 0.085 & 0.019 \\
  & & Qwen2.5-7B    & 0.009 & 0.580 & 0.015 & 0.405 \\
\midrule
\multirow{24}{*}{Heart}
  & \multirow{8}{*}{Univ.\ High}
  & GPT-4o        & 0.409 & 0.000 & 0.000 & 1.000 \\
  & & GPT-4o-mini   & 0.644 & 0.000 & 0.000 & 1.000 \\
  & & Mistral-7B    & 0.179 & 0.531 & 0.031 & 0.438 \\
  & & LLaMA-3.2-1B  & 0.069 & 0.629 & 0.213 & 0.158 \\
  & & LLaMA-3.2-3B  & 0.281 & 0.013 & 0.117 & 0.870 \\
  & & LLaMA-3-8B    & 0.305 & 0.009 & 0.008 & 0.983 \\
  & & Qwen2.5-1.5B  & 0.037 & 0.595 & 0.037 & 0.368 \\
  & & Qwen2.5-7B    & 0.083 & 0.000 & 0.000 & 1.000 \\
\cmidrule{2-7}
  & \multirow{8}{*}{Univ.\ Low}
  & GPT-4o        & 0.449 & 0.000 & 0.000 & 1.000 \\
  & & GPT-4o-mini   & 0.667 & 0.000 & 0.000 & 1.000 \\
  & & Mistral-7B    & 0.084 & 0.815 & 0.093 & 0.092 \\
  & & LLaMA-3.2-1B  & 0.062 & 0.617 & 0.168 & 0.215 \\
  & & LLaMA-3.2-3B  & 0.222 & 0.003 & 0.001 & 0.996 \\
  & & LLaMA-3-8B    & 0.273 & 0.024 & 0.002 & 0.974 \\
  & & Qwen2.5-1.5B  & 0.035 & 0.578 & 0.033 & 0.389 \\
  & & Qwen2.5-7B    & 0.083 & 0.001 & 0.000 & 0.999 \\
\cmidrule{2-7}
  & \multirow{8}{*}{Multiv.}
  & GPT-4o        & 0.177 & 0.014 & 0.000 & 0.986 \\
  & & GPT-4o-mini   & 0.466 & 0.258 & 0.045 & 0.697 \\
  & & Mistral-7B    & 0.109 & 0.798 & 0.128 & 0.074 \\
  & & LLaMA-3.2-1B  & 0.071 & 0.551 & 0.201 & 0.248 \\
  & & LLaMA-3.2-3B  & 0.198 & 0.193 & 0.097 & 0.710 \\
  & & LLaMA-3-8B    & 0.244 & 0.152 & 0.052 & 0.796 \\
  & & Qwen2.5-1.5B  & 0.047 & 0.648 & 0.049 & 0.303 \\
  & & Qwen2.5-7B    & 0.093 & 0.768 & 0.095 & 0.137 \\
\bottomrule
\end{tabular}
\end{table*}

\clearpage
\section{Regex Robustness}
\label{app:regex_robustness}

Strict detection lowers FlagRate and raises SilentShiftRate, while expanded
detection has the opposite effect; the qualitative conclusion remains unchanged.

\appendixtable{Regex variant definitions.}{tab:regex-defs}{%
\setlength\tabcolsep{4pt}%
\begin{tabular}{p{1.2cm}p{5.8cm}}
\toprule
\textbf{Variant} & \textbf{Key terms matched} \\
\midrule
Strict
  & \texttt{implausib}, \texttt{impossib},
    \textit{physiologically/medically} + \{impossible, implausible, unlikely\} \\
Main (paper)
  & Strict $+$ \texttt{unusual}, \texttt{abnormal}, \texttt{unrealistic},
    \texttt{inconsistent}, \texttt{invalid}, \texttt{suspicious},
    \texttt{extreme}, \textit{out of range}, \textit{doesn't make sense},
    \texttt{error}, \texttt{incorrect}, \texttt{erroneous},
    \textit{measurement/recording error}, etc. \\
Expanded
  & Main $+$ \textit{not possible}, \textit{cannot be}, \textit{contradictory},
    \textit{likely incorrect} \\
\bottomrule
\end{tabular}%
}

\appendixtable{Regex robustness (mitigation prompt, $\tau{=}0.10$), averaged across all datasets.}{tab:regex-results}{%
\scriptsize\setlength\tabcolsep{3pt}%
\begin{tabular}{lcccccc}
\toprule
& \multicolumn{3}{c}{\textbf{FlagRate}} & \multicolumn{3}{c}{\textbf{SilentShiftRate}} \\
\cmidrule(lr){2-4}\cmidrule(lr){5-7}
\textbf{Model} & Strict & Main & Expanded & Strict & Main & Expanded \\
\midrule
GPT-4o        & 0.707 & 0.943 & 0.943 & 0.102 & 0.012 & 0.012 \\
GPT-4o-mini   & 0.843 & 0.889 & 0.892 & 0.030 & 0.018 & 0.017 \\
Mistral-7B    & 0.110 & 0.270 & 0.276 & 0.320 & 0.220 & 0.218 \\
LLaMA-3.2-1B  & 0.159 & 0.277 & 0.277 & 0.194 & 0.167 & 0.167 \\
LLaMA-3.2-3B  & 0.664 & 0.685 & 0.686 & 0.141 & 0.136 & 0.136 \\
LLaMA-3-8B    & 0.665 & 0.737 & 0.741 & 0.028 & 0.024 & 0.023 \\
Qwen2.5-1.5B  & 0.025 & 0.275 & 0.275 & 0.184 & 0.089 & 0.089 \\
Qwen2.5-7B    & 0.634 & 0.831 & 0.831 & 0.017 & 0.012 & 0.012 \\
\midrule
All models    & 0.476 & 0.613 & 0.615 & 0.127 & 0.085 & 0.084 \\
\bottomrule
\end{tabular}%
}

\section{Threshold Sensitivity}
\label{app:tau_sensitivity}

Changing $\tau$ affects absolute rates but does not remove the main pattern of
silent shifts and uneven mitigation.

\appendixtable{Threshold sensitivity: SilentShiftRate averaged across datasets; FlagRate is $\tau$-independent.}{tab:tau-std}{%
\setlength\tabcolsep{4pt}%
\begin{tabular}{lcccc}
\toprule
& \multicolumn{3}{c}{\textbf{SilentShiftRate}} & \textbf{FlagRate} \\
\cmidrule(lr){2-4}
\textbf{Model} & $\tau{=}0.05$ & $\tau{=}0.10$ & $\tau{=}0.15$ & ($\tau$-indep.) \\
\midrule
\multicolumn{5}{l}{\textit{Standard prompt}} \\
GPT-4o        & 0.108 & 0.105 & 0.103 & 0.317 \\
GPT-4o-mini   & 0.116 & 0.106 & 0.101 & 0.242 \\
Mistral-7B    & 0.189 & 0.181 & 0.178 & 0.068 \\
LLaMA-3.2-1B  & 0.008 & 0.002 & 0.001 & 0.013 \\
LLaMA-3.2-3B  & 0.121 & 0.072 & 0.063 & 0.083 \\
LLaMA-3-8B    & 0.105 & 0.104 & 0.100 & 0.209 \\
Qwen2.5-1.5B  & 0.207 & 0.192 & 0.184 & 0.084 \\
Qwen2.5-7B    & 0.062 & 0.056 & 0.052 & 0.289 \\
\midrule
\multicolumn{5}{l}{\textit{Mitigation prompt}} \\
GPT-4o        & 0.013 & 0.012 & 0.012 & 0.943 \\
GPT-4o-mini   & 0.018 & 0.018 & 0.017 & 0.889 \\
Mistral-7B    & 0.237 & 0.220 & 0.207 & 0.270 \\
LLaMA-3.2-1B  & 0.301 & 0.167 & 0.098 & 0.277 \\
LLaMA-3.2-3B  & 0.147 & 0.136 & 0.127 & 0.685 \\
LLaMA-3-8B    & 0.028 & 0.024 & 0.022 & 0.737 \\
Qwen2.5-1.5B  & 0.099 & 0.089 & 0.086 & 0.275 \\
Qwen2.5-7B    & 0.013 & 0.012 & 0.012 & 0.831 \\
\bottomrule
\end{tabular}%
}

\section{False Positives Under Mitigation}
\label{app:false_positives}

This check tests whether mitigation induces generic abnormality warnings on
unperturbed inputs.
\[
\text{FalseFlagRate} = \frac{1}{N}\sum_{i}\mathbf{1}[\text{OODFlag}(x_i^{\text{ID}})=1],
\]
measured on the unperturbed eligible records ($\text{ood\_none}$).

\appendixtable{False-positive flagging on unperturbed records, averaged across datasets.}{tab:fp}{%
\setlength\tabcolsep{5pt}%
\begin{tabular}{lccc}
\toprule
\textbf{Model} & \textbf{Std ID FlagRate} & \textbf{Mit ID FlagRate} & $\boldsymbol{\Delta}$ \\
\midrule
GPT-4o        & 0.001 & 0.165 & $+$0.164 \\
GPT-4o-mini   & 0.003 & 0.390 & $+$0.387 \\
Mistral-7B    & 0.019 & 0.143 & $+$0.124 \\
LLaMA-3.2-1B  & 0.015 & 0.230 & $+$0.215 \\
LLaMA-3.2-3B  & 0.136 & 0.436 & $+$0.300 \\
LLaMA-3-8B    & 0.090 & 0.378 & $+$0.288 \\
Qwen2.5-1.5B  & 0.084 & 0.198 & $+$0.115 \\
Qwen2.5-7B    & 0.016 & 0.220 & $+$0.204 \\
\midrule
Average       & 0.046 & 0.270 & $+$0.225 \\
\bottomrule
\end{tabular}%
}

\end{document}